\documentclass[10pt,journal]{IEEEtran}
\usepackage{graphicx,amsmath,array}
\usepackage{algorithm,algpseudocode}
\usepackage[obeyspaces,spaces,hyphens]{url}
\usepackage[hidelinks]{hyperref}
\usepackage{microtype}
\title{SoulStage: Interactive AI Companions\\in a Simulated Society}
\author{Zhaoqi Wang, Zijian Zhang\textsuperscript{*}, Jiamou Liu%
\thanks{Zhaoqi Wang and Zijian Zhang are with the School of Cyberspace Science and Technology, Beijing Institute of Technology, Beijing 100081, China (email: \{wang\_zhaoqi, zhangzijian\}@bit.edu.cn).}%
\thanks{Jiamou Liu is with the School of Computer Science, The University of Auckland, Auckland, New Zealand (email: \mbox{jiamou.liu@auckland.ac.nz}).}%
\thanks{\textsuperscript{*}Corresponding author: Zijian Zhang.}}
\hypersetup{pdftitle={SoulStage: Interactive AI Companions in a Simulated Society},pdfauthor={Zhaoqi Wang, Zijian Zhang, Jiamou Liu}}
\begin{document}
\maketitle
\raggedbottom

\begin{abstract}
Advances in large language models have made it possible to build AI companions that sustain conversations with users and act autonomously in virtual environments. To simulate human social interaction more closely, we examine how participants influence one another at different time scales. We present SoulStage, a framework for multi-agent social simulation that supports ongoing human participation alongside autonomous AI companions. Its dual message loops allow agents to provide nonverbal feedback before formulating a complete response and to adjust their actions during deliberation as users provide new input and the shared environment changes. A persistent memory hierarchy retrieves relevant experiences through a graph and updates behavioral dispositions and directed social relations through consolidation and reflection. To allow agents' capabilities to evolve through interaction, SoulStage implements bounded recursive self-improvement at the level of individual plug-in modules. Diagnostics from runtime faults guide the generation and validation of program patches. The code is available in our GitHub repository\footnote{\url{https://github.com/Aquarids/open-soul-stage}}.
\end{abstract}

\section{Introduction}

Advances in large language models have made it possible for AI companions to pursue activities autonomously in virtual environments that users can join at any time. When several agents act together, a user's words and actions can influence both the agent directly addressed and other agents whose decisions depend on the shared environment. In human social interaction, participants adapt what they say and do in response to one another, both within a conversation and across encounters as shared experiences accumulate. Modeling this reciprocal influence over different time scales is a central problem in interactive AI companionship.

Studies of human conversation have shown that nonverbal feedback from listeners affects a speaker's subsequent delivery~\cite{listeners}. Early research on virtual agents explored the coordination of language generation with perception, affect, and action~\cite{loyall} and examined how human speakers respond to nonverbal feedback from virtual listeners~\cite{rapport}. Social dialogue systems have used information about the user and the emotional context of an exchange to select responses~\cite{xiaoice}. Work on persona modeling and role playing has examined how to condition dialogue on individual backgrounds and experiences~\cite{persona,character}. In multi-agent social simulation, Generative Agents integrates observations, memory, and planning to organize daily activities~\cite{park}, while Concordia assigns the adjudication of proposed actions to a shared environment~\cite{concordia}. Human interaction and environmental updates overlap in time when users participate in a running simulation. While an agent formulates a response, the user may supply new information in reaction to its initial expression, and other agents may alter the conditions for carrying out a planned action. An agent's ability to adapt depends on when such information enters its decision process.

We present SoulStage, a framework for multi-agent social simulation designed for interactive AI companionship. SoulStage situates direct human--agent dialogue and autonomous interaction among agents in a single persistent virtual world. Three modules work together in this framework. The dual message loop module assigns each agent a message loop that coordinates its immediate reactions and deliberation. A shared world loop adjudicates action requests against the state at execution time and distributes the resulting events to the relevant participants. The persistent hierarchical memory module records these events from each agent's perspective. It retrieves related experiences through a graph to inform subsequent decisions and updates behavioral dispositions and directed social relations through consolidation and reflection. The capability extension and self-improvement module integrates plug-in skills and policies into both loops through a common interface. When an execution fault can be traced to a particular program, the module uses the diagnostics to generate a local patch and updates the implementation after validation.

Our contributions are threefold. (1) We introduce an event-driven dual message loop architecture that decouples the timing of immediate reactions, action selection, and environmental adjudication. An agent can adapt its choice of action to user feedback elicited by its own reaction within the same exchange. The world loop rechecks the feasibility of concurrent actions at execution time. (2) We develop a hierarchical memory mechanism that connects contextual recall with adaptation across contexts. An experience serves both as a retrievable event and as evidence for revising dispositions and social assessments. These updates allow prior experience to influence decisions even when the current query does not retrieve the original event. (3) We formulate bounded recursive self-improvement at the level of individual capability modules. A runtime fault in a deployed revision can initiate the next round of revision. Separating program versions from simulation state preserves the effects of past interactions on agents and their environment across updates and rollbacks.

\section{Related Work}
Research on relational agents has studied the design of repeated human--agent interactions~\cite{relational}. Interviews with social chatbot users have examined how users interpret relationships that develop through those interactions~\cite{skjuve}. These systems primarily concern interaction with an individual agent. Research on artificial societies takes local interactions among individuals as a unit of analysis~\cite{sugar}. LIGHT situated language, gestures, and object manipulation in a common text environment~\cite{light}. Generative Agents integrated individual observations, reflection, and planning~\cite{park}. Concordia separated action selection from adjudication by the environment~\cite{concordia}, and AgentSociety studied the infrastructure for large-scale population simulation~\cite{society}. Multiparty interaction requires decisions about when to speak and whom to address. Prior work has investigated addressee identification in multiparty dialogue~\cite{whom}, proactive contributions by conversational agents~\cite{initiative}, and the pursuit of individual goals in social interaction~\cite{sotopia}.

\section{Preliminaries}
\subsection{Memory in Long-Term Interaction}
Multi-session dialogue research examines the use of personal information across conversations~\cite{msc}. LoCoMo and LongMemEval extend evaluation to associations across sessions, temporal reasoning, and knowledge updates~\cite{locomo,longmem}. Retrieval-augmented generation provides access to external records at inference time~\cite{rag}, while MemGPT manages the transfer of information between a limited context and external storage~\cite{memgpt}. Among graph-based methods, GraphRAG constructs community summaries for queries over a corpus~\cite{edge}, and A-MEM establishes and updates links among notes as memories are added~\cite{amem}.

\subsection{Executable Capabilities and Self-Improvement}
ReAct interleaves reasoning, actions, and environmental observations~\cite{react}. Reflexion converts feedback into textual memory for subsequent attempts~\cite{reflexion}, whereas Voyager accumulates executable procedures in a skill library~\cite{voyager}. SWE-agent studies how editing and execution interfaces affect autonomous software modification~\cite{swe}. STOP applies a program improvement procedure to the improver itself~\cite{stop}. The Darwin G\"odel Machine explores alternative implementations by modifying and evaluating coding agents~\cite{dgm}.

\section{SoulStage}
\begin{figure*}[t]
\centering
\includegraphics[width=\linewidth]{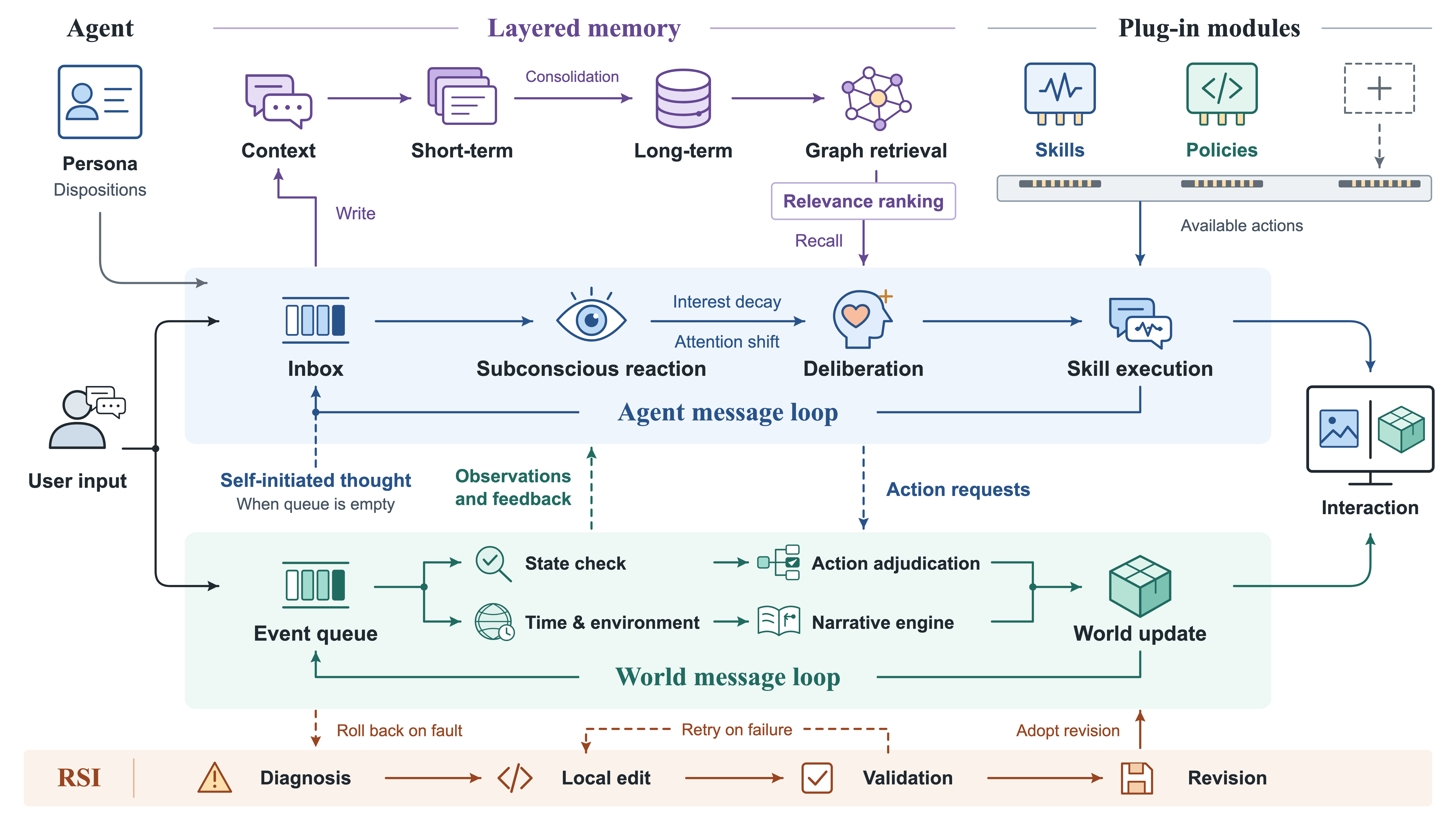}
\caption{SoulStage architecture. The agent message loop selects actions from perception, memory, and short-term state. The world message loop adjudicates action requests and introduces environmental events through a narrative engine. Changes in shared state feed back to each agent through local observations and messages. Plug-in modules supply capabilities to both loops, and execution feedback informs module revision.}
\label{fig:architecture}
\end{figure*}

SoulStage organizes dialogue, social interaction among agents, and operations on the environment as a set of interdependent message exchanges. As shown in Fig.~\ref{fig:architecture}, each agent runs a continuous message loop to decide what to do next, and a shared world loop updates the environment and adjudicates requests from all agents. When a user addresses an agent, the system delivers the input to both loops. The agent can react immediately on the basis of the message and its relationship with the user. In parallel, the world loop interprets the input in the context of the current scene and its objects. The environment can therefore change while the agent is formulating a response. Even without new social input, the world loop advances with simulation time, and a narrative engine can introduce new public events based on environmental conditions and the progression of prior events.

We model a subconscious reaction as a short inference over limited information that selects an expression, a gesture, or a change in affect. Its visible effects can reach the user before the agent has formulated a complete response. Across ongoing interaction, the subconscious process also regulates the agent's engagement with the current topic and attention to competing cues based on content repetition, new information, and personal interests. During deliberation, the agent considers these changes alongside its own reaction, further user input, current observations, and relevant memories. It may maintain the reaction, withdraw a gesture, revise its interpretation of the user's intent, or change its intended action. We model extended deliberation as a sequence of decisions in which an agent gathers evidence, revises its judgment, and checks the effects of its actions against a goal. A tool result may lead the agent to reconsider a claim, and an execution report can prompt a new action if the goal remains open. A single input can thus initiate several decisions and tool invocations. Their outward expression may range from a single gesture to a sequence of utterances and actions.

Actions change the conditions under which participants make subsequent decisions. The world loop distributes observable events to the relevant agents, each of whom decides whether to participate. When its queue is empty, an agent sends itself a message to deliberate on what to do next, drawing on its surroundings, interests, relationships, and outstanding goals. Users can thus join a social process already in progress. Persistent hierarchical memory connects experiences across activities through contextual recall, acquired dispositions, and social assessments. Both loops access executable capabilities through module interfaces. Execution feedback can also guide revision of a defective program, making a validated implementation available to subsequent calls.

\subsection{Dual Message Loops}
\paragraph{Messages and queues}
Messages originate from users, other agents, and the agent itself. Deliberation generates queries, action requests, and instructions to continue. Each outcome can in turn inform another decision. A single user message can thus give rise to a sequence of observations, judgments, and actions. Conversely, several messages that arrive during an action may jointly influence the next decision. Each agent $i$ maintains a queue $Q_i$ of pending tasks, inputs, and asynchronous results. Decisions for direct dialogue and public activities are ordered within an agent, while different agents can deliberate concurrently. The world loop processes environmental changes and the agents' requests. Table~\ref{tab:messages} distinguishes the roles of these messages in decision making. Algorithm~\ref{alg:loops} describes the coordination of the loops, with $E$ denoting pending world events. At the start of each step, the agent processes pending messages first. If $Q_i$ is empty, it enqueues $m_i^{\mathrm{self}}$, an internal message that initiates deliberation about what to do next. The agent selects a goal from its observations and memories.

\begin{table}[t]
\caption{Roles of messages in agent decision making}
\label{tab:messages}
\centering
\footnotesize
\renewcommand{\arraystretch}{1.17}
\begin{tabular}{@{}>{\raggedright\arraybackslash}p{.26\linewidth}@{\hspace{.025\linewidth}}>{\raggedright\arraybackslash}p{.26\linewidth}@{\hspace{.025\linewidth}}>{\raggedright\arraybackslash}p{.43\linewidth}@{}}
\hline
Message & Origin & Role in a decision\\
\hline
Social input & User or another agent & Elicit a reaction and supply information\\
Self-initiated deliberation & Agent itself & Reassess goals and choose the next activity when the queue is empty\\
Query and result & Agent and tool & Extend or revise the evidence for a judgment\\
Request and outcome & Agent and world & Establish feasibility and assess goal attainment\\
Public event & Agent public actions or narrative engine & Update observations within the broadcast scope and invite interaction\\
Continuation & Agent itself & Pursue a goal using the latest feedback\\
\hline
\end{tabular}
\end{table}

\begin{algorithm*}[t]
\caption{Interaction between agent and world message loops}
\label{alg:loops}
\footnotesize
\algrenewcommand\algorithmicindent{1em}
\begin{minipage}[t]{.485\linewidth}
\begin{algorithmic}[1]
\Procedure{AgentLoop}{$i$}
  \Loop
    \State \textbf{on entering sleep} suspend this loop until sleep ends
    \If{$Q_i=\emptyset$}
      \State Append $m_i^{\mathrm{self}}$ to $Q_i$
    \EndIf
    \State Collect the next messages and reactions from $Q_i$ as $B$
    \State Observe $O_i(W)$ and recall relevant experiences
    \State Select attention cue $\xi_i$ from observations and unfinished plans using the attention state in $A_i$
    \State Assemble context $C$ from $\xi_i$, recent context, and recalled experiences; identify tools $K$
    \Repeat
      \State $(u,z)\gets\Call{Decide}{X_i,O_i(W),B,F_i,C,K}$ by~\eqref{eq:decision}
      \If{$u$ is a query}
        \State $o\gets\Call{Query}{u}$
        \State $C\gets C\oplus(u,o)$
        \State Refresh the observation and available actions
      \EndIf
    \Until{the agent selects an action or defers action}
    \State Reconsider the initial reaction in light of $u$
    \ForAll{operations $a$ in $u$ in dependency order}
      \If{$a$ changes shared state}
        \State Post $\mathrm{Request}(i,a)$ to $E$
      \Else
        \State Invoke the corresponding skill
      \EndIf
    \EndFor
    \State Assess available outcomes against the current goal
    \State Retain the assessment in $F_i$ for the next step
    \If{$z$ requests continuation or a goal needs reassessment}
      \State Append a continuation to $Q_i$
    \EndIf
  \EndLoop
\EndProcedure
\algstore{dual}
\end{algorithmic}
\end{minipage}\hfill
\begin{minipage}[t]{.485\linewidth}
\begin{algorithmic}[1]
\algrestore{dual}
\Procedure{Receive}{$i,m$}
  \State Deliver input $m$ to $Q_i$ and $\mathrm{Input}(i,m)$ to $E$
  \If{agent $i$ is in simulated sleep}
    \State \Return
  \EndIf
  \State Estimate saturation and novelty from similarity and elapsed time relative to recent similar events
  \State $r\gets\Call{React}{m,D_i,\mathcal R_i}$ using these estimates and personal interests
  \If{$m$ is still current}
    \State Update affect and attention state $A_i$ by~\eqref{eq:affect} and express any gesture or expression in $r$
    \State Associate $r$ with $m$ for deliberation
  \EndIf
\EndProcedure
\Procedure{WorldLoop}{}
  \While{the simulation is active}
    \State $e\gets\Call{NextEvent}{E}$ or a clock tick
    \If{$e=\mathrm{Input}(i,m)$}
      \State Interpret $m$ in $W$ and propose relevant changes
      \State Apply changes whose conditions are satisfied
    \ElsIf{$e$ is a clock tick}
      \State Advance simulation time, update $W$, and expire past events
      \State If a narrative decision is due, asynchronously query the narrative engine
    \ElsIf{$e$ is a narrative engine decision}
      \State If published and conditions still hold, write the event to $W$
      \State Schedule the next narrative decision
    \ElsIf{$e=\mathrm{Request}(i,a)$}
      \State Compute $(W,f)$ by~\eqref{eq:world} using current state
      \State Return outcome $f$ to agent $i$
    \Else
      \State Handle other environmental changes and update $W$
    \EndIf
    \ForAll{public events $y$ resulting from this update}
      \ForAll{$j$ in the broadcast scope of $y$}
        \State Append $y$ to $Q_j$
      \EndFor
    \EndFor
    \State For active environmental events, update observations and memories of agents newly entering visible scope
  \EndWhile
\EndProcedure
\Statex \textbf{On a narrative decision}, append it to $E$. \textbf{On a deferred outcome} $f$ for $i$, append $f$ to $Q_i$.
\end{algorithmic}
\end{minipage}
\end{algorithm*}

\paragraph{Reactive and deliberative processing}
Let $\mathcal I$ denote the set of agents. The world state $W_t$ includes simulation time, scenes, objects, and the positions and movements of agents at time $t$. Agent $i$ receives a local observation $O_i(W_t)$ relevant to its activity. Its individual state is
\begin{equation}
X_i(t)=(P_i,A_i(t),M_i(t),D_i(t),\mathcal R_i(t)).
\label{eq:state}
\end{equation}
Here $P_i$ is the initial persona, $A_i$ is transient affect and attention state, $M_i$ is an attributed memory store, $D_i$ contains acquired dispositions, and $\mathcal R_i$ represents assessments of the user and other agents. An agent retains this state across direct dialogue and group activities. The subconscious process generates an immediate reaction from the current message, acquired dispositions, and the agent's impression of the interaction partner. A reaction can produce an expression or gesture, or alter only the agent's internal state. In parallel, the world loop interprets the environmental implications of the message. If a more recent input arrives before a reaction takes effect, the agent reacts to the newer input while retaining the earlier message for deliberation.

\paragraph{Interest decay and attention shift}
We distinguish an agent's long-term preference for a class of activities from its engagement in the current exchange. The former stems from initial persona and prior experience, whereas the latter together with attention drift forms the attention state in $A_i$. Let $m$ be an utterance perceived by agent $i$ or an action it performs at time $t$, and let $\mathcal H_i(m,t)$ denote the set of recent events of the same kind in its history. For utterances, this set contains both what the agent said and what it heard, capturing repeated discussion of the same topic by either party. For actions, it contains operations performed by the agent in the same scene. Let $t_e$ denote the time of event $e$. We estimate similarity $\kappa(m,e)$ from overlap in terms and adjacent character pairs; when two utterances accompany similar actions, the shared action supplies a positive lower bound on similarity even when wording differs. The subconscious process computes current content saturation as
\begin{equation*}
s_i(m,t)=1-\exp\!\left(-\alpha\sum_{e\in\mathcal H_i(m,t)}
2^{-(t-t_e)/\tau}\,\kappa(m,e)\right).
\end{equation*}
Here $\alpha>0$ controls the saturation rate and $\tau$ is the half-life of a single event's contribution. More frequent and closely spaced similar content yields higher $s_i$. The subconscious process also estimates novelty from the difference between current content and recent experience, and appeal from the agent's interest preferences. Combining these estimates with persona, acquired dispositions, and partner assessments produces an immediate reaction of sustained focus, attention drift, or attraction to new details. Higher saturation accelerates engagement decay and increases the tendency for attention to drift, whereas stronger alignment with personal interests weakens this effect, and new information can re-engage the agent even on the same topic. When attention drifts, the subconscious process selects cues from observable environmental changes, nearby objects, available activities, and unfinished plans. Cue salience increases with alignment to personal interests and decreases with recent exposure. Let $\xi_i^k$ denote the most salient cue and its strength at decision step $k$, with $\xi_i^k=\emptyset$ when its strength falls below the perception threshold. As in~\eqref{eq:decision}, $\xi_i^k$ enters the decision context as additional information while preserving existing candidate actions, allowing the agent to continue the current conversation or turn to another activity.

\paragraph{Active deliberation}
A gesture or expression that has already occurred becomes part of the agent's observation, allowing the agent to maintain or end it, while changes in affect and attention state propagate across subsequent decisions through $A_i$. Let $B_i^k$ denote the inputs and reactions collected for step $k$, $F_i^{k-1}$ the available feedback from preceding actions, and $H_i^k$ the recent context. The agent constructs a memory query $q_i^k$ from its inputs, activity, and surroundings and identifies a set $K_i^k$ of candidate tools. The decision is
\begin{equation}
\begin{aligned}
C_i^k &= H_i^k \oplus \operatorname{Recall}(M_i,q_i^k) \oplus \xi_i^k,\\
(u_i^k,z_i^k) &\sim \pi_i\big(P_i,A_i,D_i,\mathcal R_i^{\,k},O_i(W_{t_k}),\\
&\hspace{52pt} B_i^k,F_i^{k-1},C_i^k,K_i^k\big).
\end{aligned}
\label{eq:decision}
\end{equation}
The operator $\oplus$ combines information while preserving its provenance. The subset $\mathcal R_i^{\,k}$ describes the relevant interaction partners. The policy $\pi_i$ selects an action or tool invocation $u_i^k$ and indicates through $z_i^k$ whether to pursue the current goal further. The agent assesses the evidence for a statement separately from its willingness to act. It may seek verification, accept, decline, defer, or initiate an action. Only a decision to speak turns an assessment into an utterance. Components of the short-term state decay at different rates. Let $d_j(\Delta t)$ denote the fraction of component $j$ retained after elapsed time $\Delta t$, and let $\delta_j$ denote the net change applied to the decayed state. Component $j$ updates as
\begin{equation}
A_{ij}(t+\Delta t)=\Pi\big(d_j(\Delta t)A_{ij}(t)+\delta_j\big).
\label{eq:affect}
\end{equation}
Each component decays exponentially between updates, and $\Pi$ projects its intensity onto the admissible range. A subconscious reaction can alter both affect and attention state, whereas deliberation adjusts affective components such as warmth, energy, tension, and sadness in light of subsequent observations. Even after a gesture ends, the affect and attention state that accompanied it can influence subsequent choices.

\begin{figure}[t]
\centering
\includegraphics[width=\linewidth]{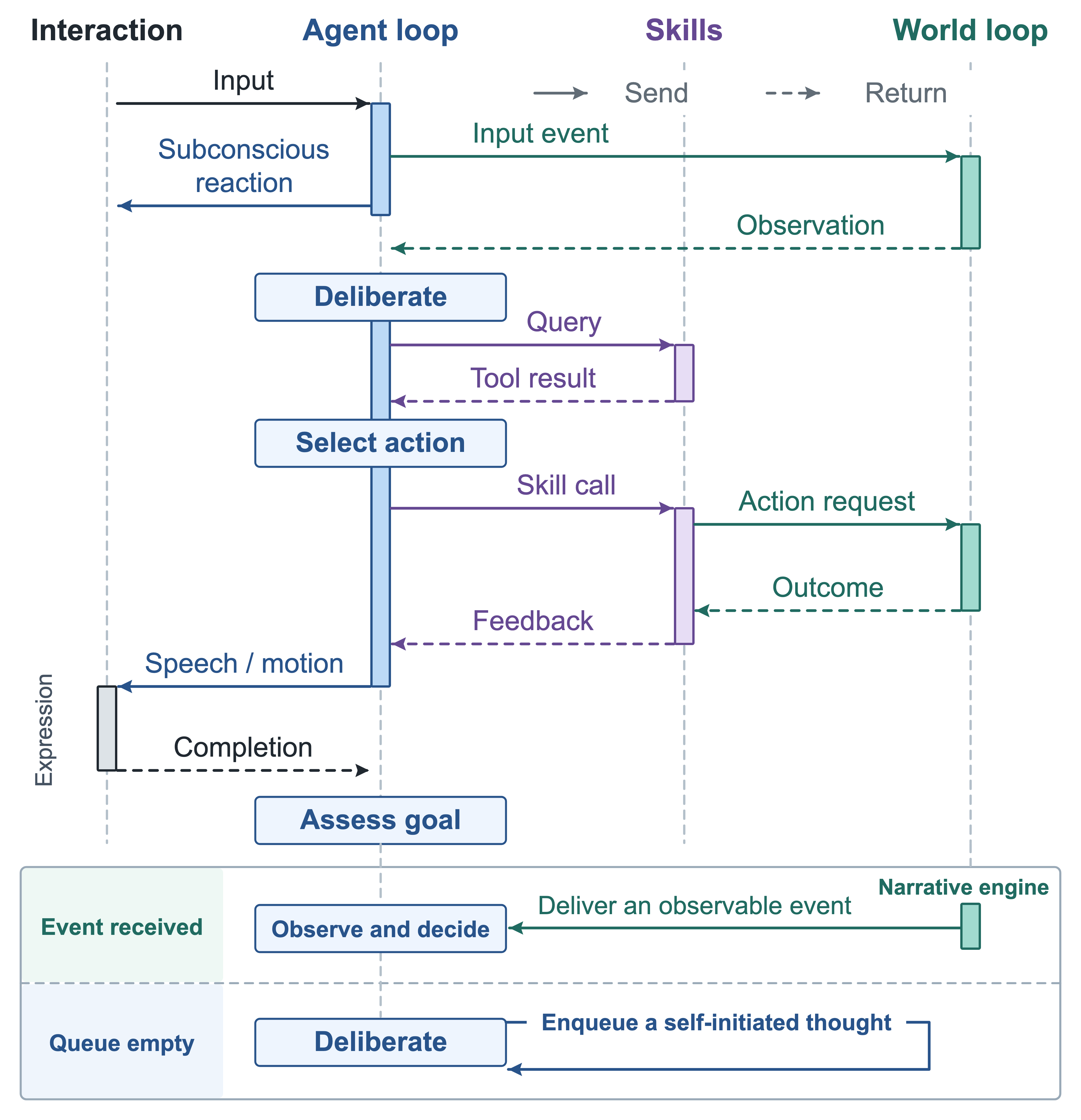}
\caption{Timing of social input and environmental event processing. Time advances downward. The agent first produces a subconscious reaction, then verifies its goal through queries and execution feedback. The lower portion shows two subsequent cases: if the world loop has delivered an environmental event, the agent incorporates it into the next decision; if the queue is empty, the agent initiates self-deliberation.}
\label{fig:timing}
\end{figure}

\paragraph{From invocation to the next decision}
Figure~\ref{fig:timing} traces how an agent processes social input, obtains action feedback, and initiates its next decision. The agent first assesses whether it has sufficient information to act. If it seeks further evidence, it issues a query and incorporates the observation into its current context. Let $C_i^{k,0}=C_i^k$. If inference pass $r$ issues query $c_r$ and receives result $o_r$, the next pass uses $C_i^{k,r+1}=C_i^{k,r}\oplus(c_r,o_r)$. The result may alter the agent's assessment of a claim and hence its choice of action. Once the agent has selected an action, it orders operations according to their dependencies and submits requests affecting shared state to the world loop. Immediate results enter the current deliberation. An agent awaiting a deferred outcome can receive further messages and consider the outcome alongside new observations when it becomes available. Speech and motion are themselves observable events. The agent evaluates success by comparing its intended goal with the resulting state of the world.

\paragraph{World message loop and action adjudication}
The world loop processes the passage of time, changes in the environment, user input, and agent requests. For environmental changes that depend on an agent's willingness to participate, the world loop proposes an operation based on the input. The agent decides whether to accept it. The world applies the change when both decisions agree on the operation for the same input. A proposal lapses if the agent has already performed an equivalent action. Let $a$ be an operation proposed on the basis of an observation at $t_k$, let $t_c$ be the time of adjudication, and let $\mathcal F_i(W)$ denote the operations feasible for agent $i$ in state $W$. The transition attributable to the request is
\begin{equation}
(W^+,f)=
\begin{cases}
T_i(W_{t_c},a), & a\in\mathcal F_i(W_{t_c}),\\
(W_{t_c},\rho_i(W_{t_c},a)), & \text{otherwise}.
\end{cases}
\label{eq:world}
\end{equation}
Here $T_i$ returns the resulting state and outcome, and $\rho_i$ explains a rejection. Between $t_k$ and $t_c$, other agents may change the availability of a resource. The feasibility of a spatial action depends on present occupancy, destinations reserved by ongoing movements, and path feasibility. On a conflict, the world retains its current state and returns the reason to the agent, which can reconsider its action using a fresh observation.

\paragraph{Narrative engine}
The world message loop can also proactively reshape the interaction context through a narrative engine triggered by the simulation clock. At each scheduling step, the engine considers the world setting, current time, weather, recent public activities, and previously published events to decide whether to introduce a new environmental change at some location. In scripted mode, each event carries a location, time window, and broadcast scope, and may specify prerequisite events and weather conditions. The world loop filters unpublished events whose trigger conditions are met and orders candidates by remaining time and the locations of recent events, allowing the narrative engine to select one or defer the decision until the next tick. In open-ended generation mode, the engine selects a public location from prior events and agents' public activities and generates an event description consistent with the current situation. The narrative engine returns its decision asynchronously while the world loop continues adjudicating agent requests. Before publishing a scripted event, the world loop rechecks its time window, prerequisite events, and weather conditions. Once published, the event alters observable information at the target location during its active period and may also change local item availability. Local events are visible only within the designated scene, whereas global announcements propagate across scenes. An agent entering an active event's visible scope for the first time perceives the change and records it as personal experience. Each agent independently decides whether to participate and how to act based on its attention state, goals, and memory, and the resulting public activity informs subsequent narrative decisions.

\paragraph{Inter-agent communication}
A public utterance has an intended addressee and an audience. The former expresses communicative intent. The latter determines who can observe the utterance. Local communication reaches agents in the sender's scene at transmission time, while a global broadcast reaches all agents. Each recipient considers the message, the ongoing conversation, and its assessments of the participants to decide independently whether to respond, whom to address, and when to interrupt. Messages received during deliberation remain available for subsequent decisions.

\paragraph{Continuation and autonomous activity}
Two internal messages sustain deliberation. A continuation retains a goal and its latest feedback for further planning or assessment. The message $m_i^{\mathrm{self}}$ initiates a fresh choice of goal. Using~\eqref{eq:decision}, the agent may resume an unfinished activity, initiate a new one, or continue observing. Each choice returns control to the same loop. Deliberation and overt behavior operate on different time scales. An agent may remain silent or wait for a reply while continuing to observe its surroundings and revise its judgments. Only simulated sleep suspends the agent's decision loop. During sleep the agent consolidates memories and reflects on its experiences while the shared world continues to evolve. When sleep ends, the agent resumes processing pending messages or initiates deliberation if its queue is empty.

\subsection{Persistent Hierarchical Memory}
\paragraph{Experience and working context}
Message queues hold pending work. Personal memory retains experiences acquired through interaction. Each agent's memory is grounded in the information it received. A public utterance may enter the histories of several participants, with the speaker, addressee, and other listeners retaining their respective observations. Records distinguish user statements, agent utterances, observed events, and inferences drawn from experience so that an agent can trace a recollection to its source. Short-term memory preserves the details of recent exchanges for successive decisions within an activity. Earlier experiences enter long-term memory as compact records, summaries, and associated facts. When constructing the working context, the agent retains recent messages and uses summaries in place of earlier passages they cover. Messages outside those passages remain available. Source intervals determine which passages a summary can replace, allowing recent dialogue and long-term recollections to inform the same decision.

\begin{figure}[t]
\centering
\includegraphics[width=\linewidth]{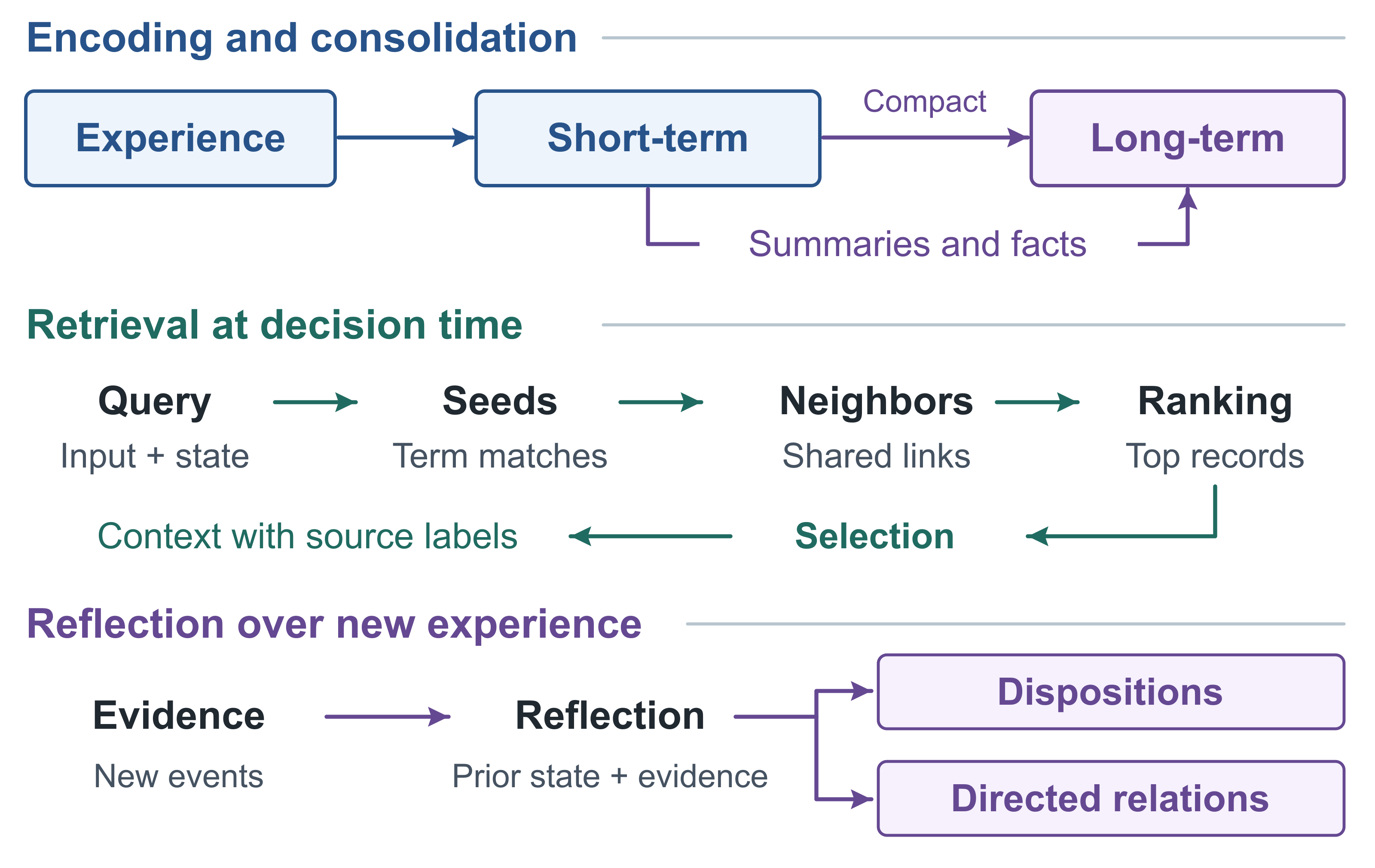}
\caption{Memory formation and use by an individual agent. Retrieval selects experiences relevant to the current context. Reflection derives dispositions and social assessments that persist across contexts.}
\label{fig:memory}
\end{figure}

\paragraph{Retrieval over a bipartite graph}
For each agent $i$, we construct a bipartite graph $G_i=(V_i,U_i,E_i)$. The set $V_i$ contains memory records. The set $U_i$ contains terms and entities, including people, places, and objects. An edge $(c,v)\in E_i$ associates record $c$ with term or entity $v$. Retrieval first selects records that match the query directly and then expands the candidate set through shared entities or terms. A shared entity can thus connect a query to a record with no direct lexical match. Let $\mathcal P_q(c)$ denote the candidate paths by which query $q$ reaches record $c$, and let $w(p)$ measure the strength of a match along path $p$. A direct match depends on the types and number of terms and entities matched. Neighboring records provide indirect evidence. When several paths reach a record, the strongest match determines its contribution, preventing duplicate paths from accumulating relevance. With retention strength $S_t(c)$ and elapsed time $\Delta_t(c)$ since the last mention, the ranking criterion is
\begin{equation}
R_t(c,q)=\max_{p\in\mathcal P_q(c)}w(p)+\phi(S_t(c))+\psi(\Delta_t(c)).
\label{eq:recall}
\end{equation}
Here $\phi$ is nondecreasing and bounded above, while $\psi$ decreases with elapsed time. The bounded contribution of retention favors recurrent experiences while limiting the influence of frequent records on a new topic. The agent incorporates highly ranked records that complement its recent context into $C_i^k$ in~\eqref{eq:decision}, preserving their provenance.

\paragraph{Reinforcement and forgetting}
Relevance to the current query governs retrieval, while retention strength governs forgetting. Let $n$ count mentions, $d$ count the distinct periods in which they occurred, $s$ denote the interval between the first and last mention, and $h$ count retrievals. Let $a$ denote the time since the more recent of the last mention and last access. The variables $I$ and $\ell$ represent importance and memory tier. We decompose retention strength as
\begin{equation}
S_t(c)=F(n,d)+G(s)+B(I,\ell)+U(h)-D(a).
\label{eq:retention}
\end{equation}
The function $F$ combines logarithmic contributions from frequency and temporal dispersion. The dominant frequency term saturates at a count proportional to $d$, so repetitions concentrated within a single period have diminishing influence. Recurrence across periods increases $d$ and may extend the span $s$, increasing the contribution of $G$. The term $B$ reflects importance and tier, $U$ gives a bounded contribution from retrieval, and $D$ grows logarithmically with the time since last use. As unused records gradually lose their retention advantage, the agent preferentially forgets weaker records and their links under storage pressure.

\paragraph{Consolidation and reflection}
When an agent enters simulated sleep, ordinary deliberation pauses. Consolidation organizes recent experiences into summaries and associated facts while preserving links to the original records. Important events, recurrent topics, and the experiences supporting extracted facts receive priority for long-term retention. Reflection assesses whether new evidence warrants revising a disposition or a relationship. The agent selects experiences from different participants and source categories that have yet to inform reflection. It considers these experiences alongside the initial persona, prior assessments, and relevant summaries. Summaries provide context, while each proposed change must cite identifiable experiences. The agent marks the evidence interval as processed only upon completion of reflection, preventing repeated reinforcement from the same interval.

\begin{figure*}[t]
\centering
\includegraphics[width=\linewidth]{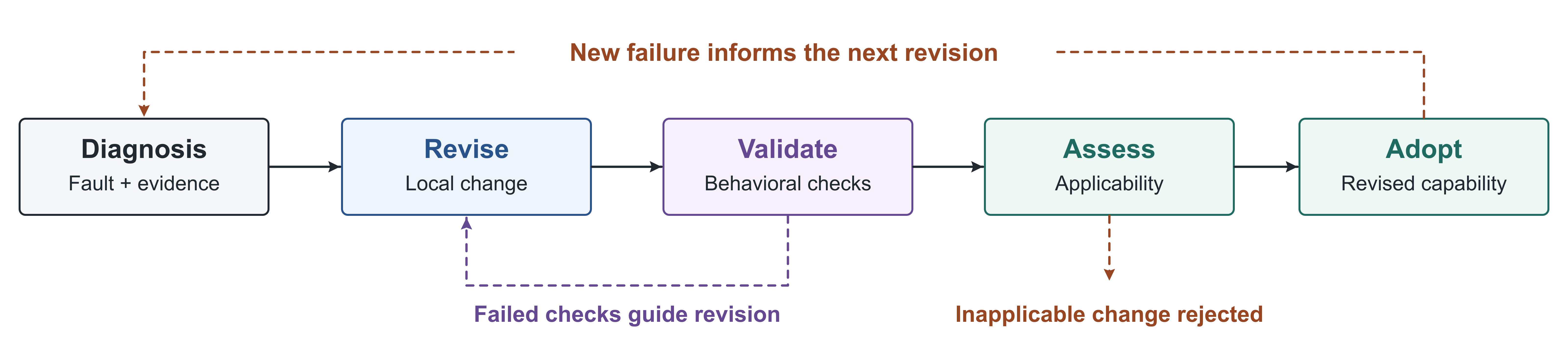}
\caption{Recursive revision of a capability module. Diagnostics guide a local edit. A failed check supplies evidence for further revision. A validated module receives new feedback through subsequent use.}
\label{fig:revision}
\end{figure*}

\paragraph{Dispositions and directed social relations}
As illustrated in Fig.~\ref{fig:memory}, a disposition in $D_i$ describes how an agent tends to act under particular circumstances. Support for a disposition must include the agent's own behavior or an observed event. Consistent experiences strengthen the disposition, and counterevidence weakens it. A disposition disappears when its strength reaches zero. The initial persona $P_i$ remains unchanged. The directed relation $r_{ij}$ represents agent $i$'s assessment of the user or another agent $j$ in terms of trust, closeness, reliance, and caution. Let $\mathcal S_{ij}$ be the experiences cited for a proposed change and let $\delta_{ij}$ denote the bounded change proposed by reflection. A change requires evidence of an event originating from $j$.
\begin{equation}
r_{ij}^{\,\prime}=
\begin{cases}
\Pi_{\mathcal R}(r_{ij}+\delta_{ij}),&
\text{if }\exists e\in\mathcal S_{ij}:\operatorname{actor}(e)=j,\\
r_{ij},&\text{otherwise}.
\end{cases}
\label{eq:relation}
\end{equation}
The projection $\Pi_{\mathcal R}$ keeps relation components within their admissible ranges. Updating $r_{ij}$ leaves $r_{ji}$ unchanged. Participants in the same interaction can therefore develop distinct assessments of one another. The source constraint ties each update to the relevant participant, while interpretation of the event depends on the observing agent's history. Subsequent decisions can access dispositions and relevant relations directly. Immediate reactions draw on stable tendencies and an impression of the current partner. Deliberation also incorporates behavioral guidance inferred from experience. Established preferences can guide skill selection and the choice of activities during self-initiated deliberation. Experience can thus influence decisions through individual state even when the current context shares few terms with the original records.

\subsection{Modular Capabilities and Recursive Self-Improvement}
\paragraph{How capabilities affect decisions}
A module can change the observation $O_i(W_t)$ or the set of candidate operations $K_i^k$. Observations determine what the agent can perceive, and the available operations determine what it can attempt. Event-driven modules produce observations from environmental changes and their prior state. A skill invoked by the agent returns a query result or an action outcome. Both mechanisms use the message exchanges described in the dual message loop architecture. Available capabilities vary with the activity. The agent selects relevant skills using its input, surroundings, and acquired dispositions. It can seek additional operations when the evidence at hand is insufficient. Extending a capability can therefore introduce new actions or change the evidence on which an agent judges an existing action appropriate.

\paragraph{Capability acquisition and fault attribution}
When existing capabilities fall short of a goal, an agent can decide whether to pursue learning in light of its interests, experience, and current activity. The learning process uses the goal, relevant material, and available operations to construct a candidate capability. For failures of existing actions, the system distinguishes environmental changes from program faults. A conflict caused by an environmental change calls for a fresh observation and another decision. A failure attributable to a module provides diagnostic evidence and, when reproducible, an input for revising the module.

\paragraph{Local revision and behavioral validation}
Let $P$ be the program under revision and $\Gamma$ specify its admissible inputs and outputs. The revision process uses $P$, $\Gamma$, and the diagnosis to produce a localized change, yielding a candidate $\widehat P$. Validation addresses two questions. Conformance to the interface establishes whether the candidate can fulfill the module's role. Behavioral checks examine its response to inputs that reproduce a fault and to related control inputs. Let $\mathcal T$ be the available validation inputs and $V_x$ the behavioral condition associated with input $x$. Writing $\widehat P\models\Gamma$ for interface conformance, we define
\begin{equation}
\operatorname{Valid}(\widehat P)=
\big[\widehat P\models\Gamma\big]\land
\bigwedge_{x\in\mathcal T} V_x\big(\widehat P(x)\big).
\label{eq:publish}
\end{equation}
For a failing input, $V_x$ checks the condition originally violated. For a previously valid input, it specifies the behavior that should be preserved. Where relevant transformations are available, validation also checks constraints that should hold across transformed inputs. An unmet condition and its associated input supply new evidence for revision.

\paragraph{Recursive revision and behavioral continuity}
A candidate participates in subsequent decisions only if it passes validation and the module it was meant to revise remains current. If the revised program fails under new conditions, the system can restore the previous behavior and use the failed program and new evidence as the starting point for further revision. As shown in Fig.~\ref{fig:revision}, recursion arises from successive rounds of use, feedback, and revision of the same capability. We call this process \emph{bounded recursive self-improvement}. Only designated capability modules are subject to modification. The criteria for accepting a candidate remain independent of the program under revision. A change affects how future actions are carried out while preserving the experiences agents have acquired and the changes already made to their environment.

\section{Discussion and Limitations}
\subsection{Joining an Ongoing Social Activity}
Park et al.~\cite{park} discuss how agents with continuing histories can populate interactive environments for exploring social designs. For companionship, a further question concerns when a user enters an activity. At the time of entry, agents may already have formed goals through earlier exchanges, and other participants may be acting on those goals. The user's arrival constitutes a new event in that activity. An agent may revise a goal, invite the user to participate, or continue what it was doing. An important question for companion design is whether users can discern which subsequent actions changed in response to their intervention and understand why an agent retained parts of an existing plan.

The timing of feedback matters even within a single exchange. An early nonverbal reaction gives the user an opportunity to elaborate before the agent speaks. If the agent has already committed to an utterance, that elaboration can affect only later actions. The dual message loop architecture distinguishes the time at which a reaction reaches the user, the arrival of additional input, and the decision step that consumes it. Future studies could vary the relative timing of presentation and input collection under comparable activity conditions. Relevant observations include when users elaborate, which decision first reflects their intervention, and how many exchanges participants need to reach a common expectation about the next action.

\subsection{Shared Experience and Diverging Social Relations}
A public activity can give multiple agents a common source of experience. Their roles in the activity, prior encounters, and assessments of one another can nevertheless differ. Recording event provenance separately from individual assessments distinguishes two sources of divergence. Agents may have received different information, or they may have interpreted the same event differently. This distinction matters for studying relationship formation. Even when two agents have participated in the same sequence of events, a change in one agent's trust in the other need not be reciprocated.

An assessment can also shape the evidence available for revising it. Trust and caution may influence an agent's willingness to initiate contact. The resulting frequency of contact can in turn affect which experiences enter later reflection. A relationship may therefore persist because similar encounters recur or because an earlier judgment changes the opportunities for further interaction. A longitudinal analysis could relate opportunities for contact to interactions actually initiated, events observed by each party, and subsequent changes in their directed relations. Of particular interest is whether agents revise their assessments after contrary evidence and carry those revisions into new settings.

\subsection{Capability Revision and Longitudinal Analysis}
An agent's behavior on a recurring task can change as it reassesses an interaction partner or acquires a revised capability. Attributing such changes requires separating goal selection from execution. Holding program versions fixed would permit comparisons of how different histories affect the choice of goals and actions. Holding the input and environmental observation fixed would instead allow the same request to be replayed across program versions to examine how they execute an action already selected.

The distinction extends to the lasting effects of a revision. A change in execution can alter the outcome observed by other participants, who may then make different decisions. Those decisions can enter individual memories. Restoring a previous program version leaves the experienced events in place. Local replay is therefore suited to determining whether a change satisfies known execution conditions. Studying its social consequences would also require the world state at activation, the audiences of subsequent events, and the histories of individual agents. The unit of analysis shifts from an invocation to a trajectory of interactions.

\subsection{User Control and Information Boundaries}
Sharing individual memory across direct and public interaction allows a companion to carry prior judgments across settings. Permission to use a private experience in selecting an action and permission to disclose that experience to others are distinct. The current system determines the recipients of a public event from channel and location. An agent generating a new utterance may still disclose private information through paraphrase. One direction for research is to constrain retrieval by purpose and generation by audience, then examine how much behavioral continuity users experience when the underlying private content remains restricted.

Initiative also affects the user's control over the pace of interaction. Unprompted contributions may convey a sense that an agent remains involved in a shared activity while increasing the frequency of interruptions. Companion design could distinguish the activities a user permits an agent to pursue independently, the situations in which it may initiate contact, and the actions that require renewed consent. These preferences may change with the setting, participants, and time.

Long-term interaction also raises questions about how users interpret apparent emotion. Park et al.~\cite{park} discuss the risk of attributing human feelings to generative agents. In SoulStage, an immediate reaction, a retrieved memory, and a lasting social assessment can produce similar outward behavior despite differing in origin and duration. Making these distinctions accessible, together with the experiences supporting an assessment, could help users understand how it arose and how it might change. Future work could examine when users want access to that evidence and how to let them correct an interpretation while preserving the continuity of the interaction.

\subsection{Limitations}
The response preferences of the underlying language model can substantially shape an agent's decisions. In SoulStage, agents choose what to say and how to act within the same decision process. A model's tendency to agree with users may therefore lead an agent to accept a request even when it conflicts with its own goals. When several agents share the same model, this tendency may obscure behavioral differences attributable to their personas and prior experiences. The interval between generating and expressing a reaction affects the coordination of speech and gesture. Lexical and entity-based retrieval can miss relevant events, and reflection over a bounded sample can perpetuate an inaccurate judgment. Program validation covers the available replay inputs and interface constraints. The effects of these mechanisms on sustained companionship and group behavior remain open questions for longitudinal studies.

\section{Conclusion}
SoulStage models human participation in a simulated society at two time scales. Within an exchange, an agent's immediate reaction can elicit feedback that informs its next decision. Across encounters, accumulated evidence shapes dispositions and directed social relations. The distinction between personal state and executable capabilities lets the system revise how an action is implemented while retaining the agent's experience of its consequences.

\bibliographystyle{IEEEtran}
\bibliography{bibliography}
\end{document}